\documentclass[a4paper,fleqn]{cas-sc}

\usepackage[numbers,square,sort&compress]{natbib}

\usepackage{lineno}
\usepackage{placeins}
\usepackage{longtable}
\usepackage{pdflscape}
\usepackage{tikz}
\AtBeginEnvironment{longtable}{\sffamily}
\makeatletter
\def\LT@makecaption#1#2#3{\LT@mcol\LT@cols c{\hbox to\z@{\hss\parbox[t]\LTcapwidth{\rightskip=0pt\sffamily\small\textbf{\color{scolor}#2}\par #3\par\vskip4pt}\hss}}}
\makeatother

\definecolor{medblue}{HTML}{0072B2}
\definecolor{genorange}{HTML}{E69F00}
\DeclareRobustCommand{\medsym}{\tikz[baseline=-0.55ex]\fill[medblue] (0,0) circle (0.42ex);}
\DeclareRobustCommand{\gensym}{\tikz[baseline=-0.55ex]\fill[genorange] (90:0.62ex) -- (210:0.62ex) -- (330:0.62ex) -- cycle;}

\newcolumntype{L}[1]{>{\raggedright\arraybackslash}p{#1}}

\newcommand{\rel}[1]{\texttt{#1}}
\newcommand{\sub}[1]{\textit{#1:}~}

\newcommand{\grp}[1]{\multicolumn{3}{@{}l}{\textbf{#1}}\\}
\newcommand{\ours}{}
\newcommand{\oursrule}{\specialrule{0.3pt}{3pt}{2pt}}
\newcommand{\botrule}{\bottomrule}

\definecolor{deltagreen}{RGB}{0,115,55}
\definecolor{cigray}{gray}{0.40}

\newlength{\sigw}
\newcommand{\sig}[1]{\makebox[\sigw][l]{$^{#1}$}}

\newlength{\sigm}
\newcommand{\msig}[1]{\makebox[\sigm][l]{$^{#1}$}}
\newcommand{\scis}[2]{%
  \begin{tabular}[c]{@{}c@{}}
    \phantom{+}#1\msig{}\\[-2pt]
    {\tiny\textcolor{cigray}{#2}}\rule[-4pt]{0pt}{0pt}%
  \end{tabular}%
}
\newcommand{\dlts}[2]{\textcolor{deltagreen}{#1\msig{#2}}}

\def\tsc#1{\csdef{#1}{\textsc{\lowercase{#1}}\xspace}}
\tsc{WGM}
\tsc{QE}

\graphicspath{{figs/}}

\begin{document}
\let\WriteBookmarks\relax
\def\floatpagepagefraction{1}
\def\textpagefraction{0.001}

\shorttitle{Semantically grounded reliability estimation for medical VLMs}

\shortauthors{U. Vedenina et al.}

\title [mode = title]{Semantically Grounded Reliability Estimation for Medical Vision--Language Models}

\renewcommand{\printorcid}{}
\author[1]{Uliana Vedenina}
\cormark[1]
\ead{uliana.vedenina@uni-ulm.de}
\credit{Conceptualization, Methodology, Software, Formal analysis, Investigation, Data curation, Visualization, Writing -- original draft}

\affiliation[1]{organization={Ulm University},
            addressline={Albert-Einstein-Allee 11},
            city={Ulm},
            postcode={89081},
            country={Germany}}

\author[1]{Sebastian Kranz}
\credit{Conceptualization, Methodology, Software, Formal analysis, Investigation, Writing -- review and editing}

\author[1]{Birte Glimm}
\credit{Funding acquisition, Methodology, Writing -- review and editing}

\author[2]{Ina Vernikouskaya}
\credit{Funding acquisition, Methodology, Writing -- review and editing}

\affiliation[2]{organization={Department of Internal Medicine II, University Hospital Ulm},
            addressline={Albert-Einstein-Allee 23},
            city={Ulm},
            postcode={89081},
            country={Germany}}

\author[3]{Cagri C{\"o}ltekin}
\credit{Methodology, Writing -- review and editing}

\affiliation[3]{organization={University of T{\"u}bingen},
            addressline={Geschwister-Scholl-Platz},
            city={T{\"u}bingen},
            postcode={72074},
            country={Germany}}

\author[4]{Catharina Lisson}
\credit{Data curation, Funding acquisition, Writing -- review and editing}

\affiliation[4]{organization={Department of Radiology, University Hospital Ulm},
            addressline={Albert-Einstein-Allee 23},
            city={Ulm},
            postcode={89081},
            country={Germany}}

\author[4]{Joachim Strobel}
\credit{Data curation, Writing -- review and editing}

\author[4]{Jonas Plathow}
\credit{Data curation, Writing -- review and editing}

\author[1]{Timo Ropinski}
\credit{Conceptualization, Funding acquisition, Methodology, Supervision, Writing -- review and editing}

\cortext[1]{Corresponding author}


\begin{abstract}
Vision--language models (VLMs) can detect findings on chest radiographs, but their reasoning is not transparent, and safe clinical use would require assessing the reliability of each prediction. Because errors depend on clinical context, the VLM's own description of the radiograph may indicate when its prediction can be trusted. Based on this hypothesis, we propose semantically grounded reliability estimation: the frozen VLM infers clinical features grounded in radiological knowledge, and a meta-model aggregates their values with the confidence score to estimate whether the prediction is correct and refine it, requiring only the image at inference and no manual annotation. The inferred features were noisy, but the meta-model used them effectively. It relied most on feature values that were inferred more correctly and, in line with the disease hierarchy, on clinically related findings. Across eight medical and general-purpose VLMs, 11 findings and two datasets, this estimate identified incorrect predictions significantly better than class-conditionally calibrated confidence scores (AUC 0.85--0.90 versus 0.76--0.86 for medical VLMs). Refined predictions significantly improved the mean diagnostic AUC by 0.08 and achieved significantly better Brier scores than calibration. Failure-mode analysis traced these gains to model-specific situations.
\end{abstract}


\maketitle

\section{Introduction}\label{sec:intro}

Vision--language models (VLMs) can detect findings on chest radiographs (CXRs) \cite{sellergren2025medgemma,zhang2023biomedclip,lee2025cxrllava,nath2025vila,zambra2025clinically,yang2025constructing}. In zero-shot use, a VLM is shown the radiograph and asked whether a finding, such as a \textit{pleural effusion}, is present \cite{ryu2025vision}. This use is attractive, because it requires no labeled training data, extends to any finding that can be named and leaves the model unchanged.

The predictions of VLMs, however, remain error-prone, and their errors vary systematically across patient groups \cite{yang2025demographic}. Clinical use therefore requires an assessment of the reliability of each individual prediction \cite{kompa2021second}. The most direct signal is the confidence score (CS), the probability that the model assigns to the presence of the finding, which has been proposed as a reliability indicator for language models answering medical questions \cite{bentegeac2025token}. In medical VLMs, however, CS remains high even for predictions that do not depend on the image \cite{sadanandan2026consistent} and separates correct from incorrect predictions only at close to chance level \cite{xia2024cares,du2025confidence}. Post-hoc calibration by temperature scaling, Platt scaling or isotonic regression \cite{guo2017calibration,platt1999probabilistic,zadrozny2002transforming}, widely regarded as essential for clinical prediction models \cite{vancalster2019calibration,huang2020tutorial}, adjusts the level of the score and, when fitted separately for positive and negative predictions, accounts for the different error rates of the two classes. Because it remains a function of the score alone, however, two predictions with the same confidence receive the same calibrated probability irrespective of the image content. Recently introduced decision models go one step further and fine-tune the model to answer closed questions with a calibrated probability for each option \cite{nimble2026}, but their probabilities, too, indicate how far an answer can be trusted, not why. Identifying incorrect predictions therefore requires information beyond CS.

Previous work has drawn this information from other sources. Misclassification predictors for CXR classifiers combine the model output with characteristics of the patient and the examination, such as age and the number of views, to identify predictions that are likely to be wrong \cite{chen2021chexbreak}. In clinical risk prediction, the reliability of individual predictions has been estimated from interpretable rules on the patient's risk factors \cite{valente2021new}, and the uncertainty of a prediction from its agreement with a subgroup analysis based on a clinical reporting lexicon \cite{wang2025concordance}. Subgroup analyses locate groups of cases where a model underperforms \cite{oakden2020hidden,bannur2021hierarchical,subbaswamy2024data,ghosh2025ladder,wang2023error}, and uncertainty estimates flag individual predictions \cite{ahmed2022failure,zenk2025comparative,farquhar2024detecting,lambert2024trustworthy}. These approaches, however, require information beyond the image, describe failures at the level of populations, or depend on modifying the model, training multiple models or repeated sampling.

We take a different approach and estimate the reliability of each prediction from the image alone, using the VLM's own structured clinical description of the image. This description consists of a fixed set of features with a defined clinical meaning, derived from radiology reports and standardized with medical ontologies, where available. The features cover what a radiologist assesses and reports, for example whether an observation such as an \textit{opacity} is present and where it is located, whether the \textit{heart} is enlarged, and whether a \textit{central venous catheter} is visible and where its tip lies. They also cover how the image was acquired, for example in \textit{anteroposterior projection} with the patient \textit{supine}. We hypothesize that this description is more informative about reliability than CS, because it shows the clinical context in which a prediction is made. A prediction of \textit{pneumonia}, for example, is more plausible when the VLM also describes a \textit{consolidation} as present, and less plausible when it describes no abnormality of the lung, even if both predictions have the same CS. A meta-model can learn such relations from the feature values and CS of labeled cases and estimate the probability that a prediction is correct, called the reliability estimate. Although many inferred feature values disagreed with the radiology report, the meta-model learned to use them effectively. For MedGemma-27B, for example, it relied most on feature values that were inferred more correctly and, in line with the disease hierarchy, on clinically related findings.

Because the reliability estimate is grounded in the clinical description of the image, we call our approach semantically grounded reliability estimation (SGRE). It requires only the image at inference and no manual annotation. We evaluated it on three medical and five general-purpose VLMs and 11 findings in two large-scale medical imaging datasets, MIMIC-CXR and CheXpert, with features derived from the reports of only one of them.

Our contributions are threefold. (1) On average, our reliability estimate discriminates between correct and incorrect predictions significantly better than class-conditionally calibrated CS (CC Platt). (2) The refined probabilities significantly improve the diagnostic AUC over CS for every VLM, most for the weakest models, and achieve significantly better Brier scores than temperature scaling, Platt scaling and isotonic regression. (3) The gains of the refined probabilities over Platt scaling can be traced to failure modes of the CS, situations where the VLM reports a particular feature value and the calibrated CS misjudges the reliability of its predictions.

Section~\ref{sec:method} introduces SGRE, Section~\ref{sec:setup} describes the experimental setup, Section~\ref{sec:results} reports the results, Section~\ref{sec:failure} analyzes the failure modes, and Section~\ref{sec:discussion} discusses the results.

\section{Semantically grounded reliability estimation}\label{sec:method}

\subsection{Overview}\label{sec:overview}

\begin{figure}[pos=t]
\centering
\includegraphics[width=\linewidth]{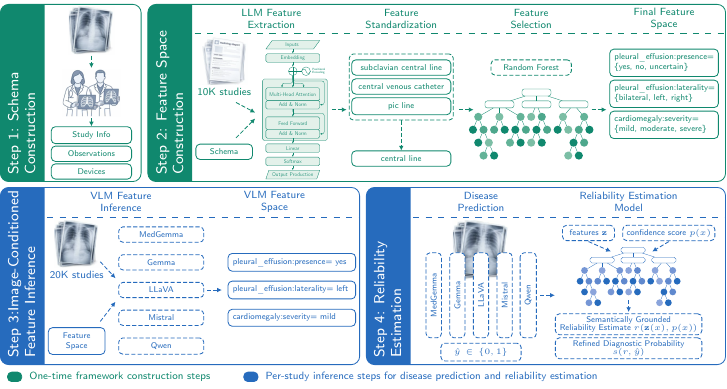}
\caption{\textbf{Overview of semantically grounded reliability estimation (SGRE).} (1) A schema of visually assessable chest radiograph information is defined together with our medical co-authors. (2) An LLM transforms radiology reports into structured representations, from which a fixed set of clinical features is constructed through normalization and feature selection. Steps 1 and 2 are performed once. (3) The frozen VLM infers the values of the features from the images of each study. (4) The frozen VLM predicts the target finding with its confidence score (CS). From the feature values and CS, a meta-model estimates $r$, the probability that the prediction is correct, and converts it into a refined diagnostic probability $s$.}
\label{fig:overview}
\end{figure}

SGRE estimates the reliability of each prediction of a frozen VLM from noisy clinical features in four steps (Fig.~\ref{fig:overview}). The input of a VLM is a study, which comprises all radiographs of one examination. The first two steps construct the feature space and are performed only once, and the last two are performed for each VLM and study. First, a schema of visually assessable chest radiograph information is defined together with our medical co-authors. Second, an LLM derives structured representations of radiology reports, from which the feature space is constructed through normalization and feature selection. Third, the VLM infers the values of these features from the images of the study, which gives its clinical description of the study. Fourth, the VLM predicts the target finding with its CS, and a meta-model uses the feature values and CS to estimate the probability that the prediction is correct. This reliability estimate is then converted into a refined diagnostic probability.

\subsection{Schema construction}\label{sec:schema}

The first step is schema construction. We developed the schema in structured working sessions with two of our medical co-authors, a board-certified radiologist and a radiology resident. The sessions addressed which information is visually assessable on chest radiographs, which findings are clinically relevant and how they are described in routine reports. The schema was refined iteratively until consensus was reached.

The schema serves as a template for describing a study in a structured way. It covers how the study was acquired, which radiological findings are present or absent and which support devices are visible, together with their characteristics. Findings and devices are not restricted to a fixed list, so that any finding or device mentioned in a report can be extracted. The complete schema is given in Table~\ref{stab:schema_supplementary}.

\subsection{Feature space construction}\label{sec:featurespace}

Using the schema and the 10,000 reports of the construction set (Section~\ref{sec:datasets}), we built a feature space that is shared by all VLMs and datasets. 

First, medgemma-27b-text-it (Google), prompted in the role of a radiologist \cite{kong2024better}, converted each free-text report into a structured form that follows the schema. In this form, everything the report describes is an \emph{entity}: the study itself, each observation, such as a radiological finding, and each device. Each entity has \emph{attributes}, which are its characteristics, and each attribute takes a \emph{value}. For example, the report sentence ``moderate left pleural effusion'' becomes the entity \textit{pleural effusion} with the attributes presence, laterality and severity, whose values are \textit{present}, \textit{left} and \textit{moderate}. Likewise, the entity \textit{study} has attributes such as projection, with values such as \textit{AP} or \textit{PA}. We call an entity together with one of its attributes a feature, and write a feature value as \textit{entity: attribute = value}, for example \textit{pleural effusion: laterality = left}. Because findings and devices were extracted in the words of the reports, the same concept often appeared under different names.

In the second stage, we post-processed the features and their values. Names were normalized by lemmatization and splitting of coordinated phrases, and values assigned to the wrong attribute were reassigned. To merge synonyms, such as \textit{et tube} and \textit{endotracheal tube}, we then matched the names of observations, devices and anatomical locations to UMLS \cite{bodenreider2004unified} where possible. Where several candidate concepts were returned, our medical co-author selected the appropriate one. Names without a UMLS match were matched to RadLex \cite{langlotz2006radlex}. Finally, GPT-5.5 (OpenAI) grouped the remaining entity names into lexical and semantic synonyms, which we verified. Post-processing reduced the 10,719 unique features to 7,642 candidate features.

This feature space was still too large, so in the third stage, we reduced it with a random forest (RF). For each target finding, we trained an RF to predict its report-derived label from the candidate features, excluding the features of the finding itself. We then selected the features with the highest variable importance, that is, the union of the 200 most important features over all findings and the 100 most important features for each target finding.

In the fourth stage, we fixed the values from which the VLM selects for each feature at inference. Besides the values observed in the construction reports, they include all values that our medical co-authors defined in the schema, so that the VLM can also select values that never occurred in these reports. Additionally, a presence feature with the values \textit{absent}, \textit{present} and \textit{uncertain} was added to every observation and device that did not have one yet.

The resulting feature space comprises 368 features of 177 entities (Table~\ref{tab:schema}). Besides one study entity that describes the image acquisition, it contains observations, ranging from broad ones such as \textit{opacification} to specific ones such as \textit{costophrenic angle blunting}, and devices, such as \textit{endotracheal and chest tubes, central venous catheters} and \textit{pacemakers}. The complete feature space is listed in Table~\ref{stab:features}.

\begin{table}[pos=t]
\caption{\textbf{Feature space.} Attributes of the feature space with their values and the number of features with each attribute.}
\label{tab:schema}
\setlength{\tabcolsep}{3pt}
\begin{tabular}{@{}llL{5.5cm}r@{}}
\toprule
Entity type & Attribute & Values & Features \\
\midrule
\multirow{3}{*}{Study} & Acquisition mode & portable, standard & 1 \\
 & Projection & AP, PA, lateral, decubitus, lordotic, oblique & 1 \\
 & Patient position & supine, semi-erect, upright, sitting upright & 1 \\
\midrule
\multirow{4}{*}{Observation} & Region & upper, middle, lower, central, peripheral & 23 \\
 & Severity & minimal, mild, moderate, severe, marked & 15 \\
 & Morphology & shape and density terms (e.g. nodular, calcified) & 9 \\
 & Distribution & focal, multifocal, patchy, diffuse & 4 \\
\midrule
Device & Tip position & 5--35 location terms per feature (79 in total) & 7 \\
\midrule
\multirow{4}{*}{\begin{tabular}[c]{@{}l@{}}Observation\\ and device\end{tabular}} & Presence & absent, present, uncertain & 176 \\
 & Laterality & left, right, bilateral, unilateral, midline & 52 \\
 & Location & 1--33 location terms per feature (155 in total) & 75 \\
 & Size unit & mm, cm, \% & 4 \\
\botrule
\multicolumn{4}{r@{}}{Total = 368} \\
\end{tabular}
\end{table}

\subsection{Image-conditioned feature inference}\label{sec:inference}

Each VLM inferred the values of all 368 features from the images of every study. In preliminary experiments, asking for all features in a single request produced incomplete and hallucinated outputs. We therefore queried the VLM once per entity. Decoding was constrained to the allowed values of each feature, so that every output was valid. Presence was asked first. If an observation or device was answered as absent or uncertain, all of its remaining features were set to \textit{not applicable}.

The inferred values were used without correction to train the meta-models (Section~\ref{sec:noise}).

\subsection{VLM prediction of target findings}\label{sec:prediction}

To obtain VLM predictions, we followed the commonly used zero-shot classification setup \cite{ryu2025vision}. Each VLM, prompted in the role of a radiologist \cite{kong2024better}, received the images of a study and the name of the finding:

{\small
\begin{verbatim}
You are an expert chest radiologist.
You are shown chest X-ray images from the same study.
Decide if the target finding is present in the images.

Rules:
- Answer 1 if the target finding is present.
- Answer 0 if the target finding is absent.
- Return exactly one character: 0 or 1.
- Do not provide explanations or extra text.
\end{verbatim}
}

From the next-token distribution $P(t\mid x)$, we took the probabilities of the tokens $t_0$ and $t_1$, corresponding to the outputs 0 and 1, and computed CS
\begin{equation}
p(x) = \frac{P(t_1 \mid x)}{P(t_0 \mid x) + P(t_1 \mid x)}.
\end{equation}
The binary prediction is $\hat{y} = 1$ if $p(x) > 0.5$ and $\hat{y} = 0$ otherwise. Given the reference label $y$, the prediction is correct ($c = 1$) if $\hat{y} = y$ and incorrect ($c = 0$) otherwise.

\subsection{Reliability estimate and refined diagnostic probability}\label{sec:sgre}

We denote the inferred feature vector as $z(x)$. Using $z(x)$ and $p(x)$, we estimate the probability that the prediction of the VLM is correct, the reliability estimate,
\begin{equation}
r\big(z(x), p(x)\big) = P\big(c = 1 \mid z(x), p(x), \hat{y}\big),
\end{equation}
and convert it into a refined diagnostic probability,
\begin{equation}
s(r, \hat{y}) =
\begin{cases}
r, & \hat{y} = 1,\\
1 - r, & \hat{y} = 0.
\end{cases}
\end{equation}
If the VLM predicted the finding as present, the refined probability is thus the probability that this prediction is correct, and if it predicted the finding as absent, it is the probability that this prediction is wrong.

\section{Experimental setup}\label{sec:setup}

\subsection{Datasets}\label{sec:datasets}

We conducted the experiments on the MIMIC-CXR and CheXpert datasets.

MIMIC-CXR contains CXRs and free-text reports from Beth Israel Deaconess Medical Center, Boston, acquired between 2011 and 2016 \cite{johnson2019mimic}. We used the JPG images (MIMIC-CXR-JPG Version 2.1.0) \cite{PhysioNet-mimic-cxr-jpg-2.1.0} and the findings and impression sections of the reports, both obtained from PhysioNet \cite{pollard_physionet_2026}. We drew two disjoint subsets: the construction set (10,000 studies from 2,857 patients) that we used only to construct the feature space, and the evaluation set (20,000 studies from 14,133 patients) that we used to train and evaluate the methods.

CheXpert contains chest radiographs acquired at Stanford Health Care between 2002 and 2017 \cite{irvin2019chexpert}. The corresponding reports were obtained from CheXpert Plus \cite{chambon2024chexpert}. As the evaluation set, we randomly drew 20,000 studies from 15,037 patients. CheXpert was not used at any stage of feature construction and thus served as a test of transferring the feature space to an out-of-distribution dataset. The two datasets differ substantially in image acquisition. For example, in the CheXpert evaluation set, 84.4\% of studies with a frontal image were acquired in AP projection and 16.9\% included a lateral view, compared with 60.8\% and 47.3\% in the MIMIC-CXR evaluation set.

We processed each patient study as a whole, with all available images passed to the VLM, up to eight images for MIMIC-CXR and up to three for CheXpert.

The target findings are 11 of the 14 CheXpert labels \cite{irvin2019chexpert}: atelectasis, cardiomegaly, consolidation, enlarged cardiomediastinum, fracture, lung lesion, lung opacity, pleural effusion, pneumonia, pneumothorax and pulmonary edema. The other three labels were excluded. \textit{No Finding} denotes the absence of any abnormality, \textit{Support Devices} does not constitute a pathology, and \textit{Pleural Other} has been found too vague for consistent annotation \cite{wollek2024german}.

The reference label for each finding was derived from the corresponding reports using medgemma-27b-text-it, run with the transformers library, with uncertain findings treated as absent.

\subsection{Vision--language models}\label{sec:vlms}

We evaluated three medical VLMs of the MedGemma family \cite{sellergren2025medgemma} and five general-purpose VLMs \cite{team2025gemma,mistral2025small31,bai2025qwen3,li2024llava} (Table~\ref{tab:models}). The models cover different sizes and architectures. All models were obtained from Hugging Face. Prediction of findings used the transformers library, and feature inference used the vLLM library with prefix caching and batching. All inference was run on NVIDIA A100, RTX 6000 Ada Generation and RTX PRO 6000 Blackwell GPUs. As an example, with MedGemma-4B on one RTX PRO 6000 Blackwell GPU, inferring the full feature space took 3.35~s per study in a batch of 50 studies.

\begin{table}[pos=t]
\caption{\textbf{Vision--language models evaluated.} Short names are used throughout the paper.}
\label{tab:models}
\centering
\footnotesize
\setlength{\tabcolsep}{2.5pt}
\begin{tabular}{@{}lllll@{}}
\toprule
Model & Short name & Domain & Size & Identifier \\
\midrule
MedGemma-27B & MG-27B & Medical & 27B & \texttt{google/medgemma-27b-it} \\
MedGemma-4B & MG-4B & Medical & 4B & \texttt{google/medgemma-4b-it} \\
MedGemma-1.5-4B & MG-1.5 & Medical & 4B & \texttt{google/medgemma-1.5-4b-it} \\
Gemma-3-27B & G-27B & General & 27B & \texttt{google/gemma-3-27b-it} \\
Gemma-3-4B & G-4B & General & 4B & \texttt{google/gemma-3-4b-it} \\
Mistral-Small-3.1-24B & Mistral & General & 24B & \texttt{mistralai/Mistral-Small-3.1-24B-Instruct-2503} \\
Qwen3-VL-8B & Qwen3 & General & 8B & \texttt{Qwen/Qwen3-VL-8B-Instruct} \\
LLaVA-OneVision-0.5B & LLaVA & General & 0.5B & \texttt{llava-hf/llava-onevision-qwen2-0.5b-ov-hf} \\
\botrule
\end{tabular}
\end{table}

\subsection{Meta-model and baselines}\label{sec:baselines}

Our primary meta-model was an RF from the R package grf, with 4,000 trees, honest splitting disabled and all hyperparameters tuned. RF averages many decision trees. Each of them splits the studies by their feature values and CS. Fitted to the correctness indicator $c$, it estimates $r$ as the share of correct predictions among studies with similar inputs. It was fitted separately to the positive and to the negative predictions of a VLM for a finding.

To identify incorrect predictions, $r$ was compared with the confidence of the given prediction, $p(x)$ for $\hat{y}=1$ and $1-p(x)$ for $\hat{y}=0$, and with Platt scaling, fitted to $c$ for positive and negative predictions separately (CC Platt). The comparison with the latter method shows how much of the advantage of the meta-model comes from the features rather than from separating positive and negative predictions. 

Our refined diagnostic probability $s$ was compared with CS and with three calibration methods fitted to the reference label: temperature scaling, which divides the logit of $p(x)$ by a temperature fitted by minimizing the log loss \cite{guo2017calibration}, Platt scaling, a logistic regression on the logit of $p(x)$ \cite{platt1999probabilistic}, and isotonic regression \cite{zadrozny2002transforming}. All three are increasing functions of $p(x)$, Platt scaling as long as its fitted slope is positive, so that they change the calibration of CS but not its ranking of the studies.

\subsection{Evaluation}\label{sec:evaluation}

All estimates are out-of-sample predictions from five-fold cross-validation. The reported metrics are the correctness AUC ($r$ against $c$), computed over positive and negative predictions together, the diagnostic AUC ($s$ against $y$) and the Brier score, which is the mean squared difference between a probability and the reference label and is 0 for perfect probabilities,
\begin{equation}
\mathrm{BS} = \frac{1}{n}\sum_{i=1}^{n} (y_i - s_i)^2.
\end{equation}

We refer to each combination of a VLM and a finding as a model--finding pair. Each method was evaluated on 88 pairs per evaluation set, 66 pairs of the medical and 110 pairs of the general-purpose VLMs over both sets. AUCs were compared with the paired DeLong test, and Brier scores with a paired $t$-test on the per-study squared errors. $P$ values were adjusted with the Holm correction across the 88 model--finding pairs of each dataset, separately for each comparison. Differences with $P<0.05$ are called significant, and the tables additionally mark $P<0.01$ and $P<0.001$.

\section{Results}\label{sec:results}

In this section, we report how well SGRE identified incorrect predictions (Section~\ref{sec:res_correctness}), its diagnostic discrimination (Section~\ref{sec:res_diagnostic}) and the accuracy of its probabilities (Section~\ref{sec:res_brier}).

\subsection{Identification of incorrect predictions}\label{sec:res_correctness}

CS is a poor guide to whether a prediction is correct. Its correctness AUC ranged from 0.40 to 0.65 for the medical and from 0.43 to 0.61 for the general-purpose VLMs, and for several VLMs AUC was below 0.5, so that incorrect predictions received higher confidence than correct ones (Table~\ref{tab:auc}). This reflects the tendency of most VLMs to predict findings far more often than they occur, which is analyzed in Section~\ref{sec:disc_cs}. CC Platt, which calibrates positive and negative predictions separately, closed much of this gap, reaching 0.76--0.86 for the medical VLMs.

The reliability estimate of SGRE showed further improvements for every VLM on both datasets. For the medical VLMs, it reached correctness AUCs of 0.85--0.90 and exceeded CC Platt by 0.02--0.08, an improvement that was significant in 65 of 66 model--finding pairs (Table~\ref{stab:correctness_auc}). For the general-purpose VLMs, SGRE reached 0.63--0.84, with gains over CC Platt of 0.01--0.07.

\begin{table}[pos=p]
\caption{\textbf{Correctness AUC, diagnostic AUC and Brier score on MIMIC-CXR and CheXpert.} Each value is the mean over 11 findings. The correctness AUC compares the confidence score (CS), class-conditional Platt scaling (CC Platt) and the reliability estimate of SGRE (ours). The diagnostic AUC compares CS and the refined diagnostic probability of SGRE. The Brier score compares CS after temperature scaling (Temp.), Platt scaling (Platt) and isotonic regression (Iso.) with the refined diagnostic probability of SGRE. Values in grey are 95\% confidence intervals from 10,000 bootstrap replicates, where the studies of each finding were resampled with replacement. The $\Delta$ rows (green) give the difference between SGRE and the method named in the block heading. SGRE was significantly better for every VLM and metric. $^{*}P<0.05$, $^{**}P<0.01$, $^{***}P<0.001$ (paired bootstrap test with Holm correction across the eight VLMs of each dataset). VLM names are abbreviated as in Table~\ref{tab:models}.}
\label{tab:auc}
\centering
\footnotesize
\renewcommand{\arraystretch}{0.9}
\renewcommand{\scis}[2]{\begin{tabular}[c]{@{}c@{}}\phantom{+}#1\msig{}\\[-3pt]{\tiny\textcolor{cigray}{#2}}\end{tabular}}
\setlength{\tabcolsep}{4pt}
\begin{tabular}{lcccccccc}
\toprule
 & \multicolumn{3}{c}{Medical VLMs} & \multicolumn{5}{c}{General-purpose VLMs} \\
\cmidrule(lr){2-4}\cmidrule(l){5-9}
 & MG-27B & MG-4B & MG-1.5 & G-27B & G-4B & Mistral & Qwen3 & LLaVA \\
\midrule
\addlinespace[3pt]
\multicolumn{9}{c}{\textbf{MIMIC-CXR}} \\
\addlinespace[2pt]
\multicolumn{9}{l}{\textbf{Correctness AUC} $\uparrow$ ($\Delta$, SGRE vs CC Platt)} \\
\addlinespace[2pt]
CS & \scis{0.583}{0.580--0.586} & \scis{0.653}{0.651--0.656} & \scis{0.404}{0.402--0.407} & \scis{0.445}{0.443--0.448} & \scis{0.516}{0.514--0.519} & \scis{0.428}{0.426--0.431} & \scis{0.607}{0.605--0.610} & \scis{0.499}{0.495--0.502} \\
CC Platt & \scis{0.861}{0.859--0.863} & \scis{0.854}{0.852--0.856} & \scis{0.848}{0.847--0.850} & \scis{0.766}{0.764--0.768} & \scis{0.792}{0.790--0.794} & \scis{0.707}{0.704--0.709} & \scis{0.820}{0.818--0.823} & \scis{0.696}{0.693--0.699} \\
\ours SGRE & \scis{0.879}{0.877--0.881} & \scis{0.881}{0.879--0.883} & \scis{0.897}{0.896--0.898} & \scis{0.817}{0.815--0.819} & \scis{0.833}{0.831--0.835} & \scis{0.780}{0.778--0.782} & \scis{0.835}{0.833--0.838} & \scis{0.710}{0.707--0.714} \\
\cmidrule(l){2-9}
\ours $\Delta$ & \dlts{+0.018}{***} & \dlts{+0.027}{***} & \dlts{+0.049}{***} & \dlts{+0.051}{***} & \dlts{+0.041}{***} & \dlts{+0.073}{***} & \dlts{+0.015}{***} & \dlts{+0.014}{***} \\
\cmidrule{1-9}
\addlinespace[4pt]
\multicolumn{9}{l}{\textbf{Diagnostic AUC} $\uparrow$ ($\Delta$, SGRE vs CS)} \\
\addlinespace[2pt]
CS & \scis{0.753}{0.749--0.756} & \scis{0.741}{0.738--0.745} & \scis{0.691}{0.687--0.694} & \scis{0.543}{0.539--0.547} & \scis{0.503}{0.499--0.507} & \scis{0.514}{0.510--0.518} & \scis{0.684}{0.680--0.687} & \scis{0.418}{0.414--0.422} \\
\ours SGRE & \scis{0.777}{0.774--0.780} & \scis{0.784}{0.780--0.787} & \scis{0.779}{0.776--0.783} & \scis{0.629}{0.626--0.633} & \scis{0.633}{0.629--0.637} & \scis{0.640}{0.636--0.644} & \scis{0.706}{0.703--0.710} & \scis{0.604}{0.600--0.608} \\
\cmidrule(l){2-9}
\ours $\Delta$ & \dlts{+0.024}{***} & \dlts{+0.043}{***} & \dlts{+0.088}{***} & \dlts{+0.086}{***} & \dlts{+0.130}{***} & \dlts{+0.126}{***} & \dlts{+0.022}{***} & \dlts{+0.186}{***} \\
\cmidrule{1-9}
\addlinespace[4pt]
\multicolumn{9}{l}{\textbf{Brier score} $\downarrow$ ($\Delta$, SGRE vs best calibration)} \\
\addlinespace[2pt]
Temp. & \scis{0.1976}{0.1970--0.1983} & \scis{0.1923}{0.1916--0.1930} & \scis{0.2571}{0.2569--0.2573} & \scis{0.2991}{0.2986--0.2996} & \scis{0.2373}{0.2367--0.2379} & \scis{0.2571}{0.2569--0.2574} & \scis{0.1994}{0.1988--0.2001} & \scis{0.1927}{0.1921--0.1934} \\
Platt & \scis{0.1131}{0.1122--0.1139} & \scis{0.1154}{0.1146--0.1163} & \scis{0.1229}{0.1220--0.1237} & \scis{0.1364}{0.1355--0.1373} & \scis{0.1373}{0.1365--0.1382} & \scis{0.1365}{0.1357--0.1374} & \scis{0.1223}{0.1214--0.1231} & \scis{0.1340}{0.1331--0.1349} \\
Iso. & \scis{0.1125}{0.1117--0.1133} & \scis{0.1142}{0.1134--0.1151} & \scis{0.1220}{0.1211--0.1228} & \scis{0.1363}{0.1354--0.1371} & \scis{0.1368}{0.1360--0.1377} & \scis{0.1368}{0.1359--0.1376} & \scis{0.1218}{0.1210--0.1227} & \scis{0.1375}{0.1366--0.1384} \\
\ours
SGRE & \scis{0.1066}{0.1058--0.1074} & \scis{0.1052}{0.1044--0.1060} & \scis{0.1065}{0.1057--0.1073} & \scis{0.1294}{0.1286--0.1303} & \scis{0.1294}{0.1285--0.1302} & \scis{0.1284}{0.1275--0.1292} & \scis{0.1192}{0.1183--0.1200} & \scis{0.1322}{0.1313--0.1331} \\
\cmidrule(l){2-9}
\ours
$\Delta$ & \dlts{$-$0.0059}{***} & \dlts{$-$0.0090}{***} & \dlts{$-$0.0155}{***} & \dlts{$-$0.0069}{***} & \dlts{$-$0.0074}{***} & \dlts{$-$0.0081}{***} & \dlts{$-$0.0026}{***} & \dlts{$-$0.0018}{***} \\
\cmidrule{1-9}
\addlinespace[3pt]
\multicolumn{9}{c}{\textbf{CheXpert}} \\
\addlinespace[2pt]
\multicolumn{9}{l}{\textbf{Correctness AUC} $\uparrow$ ($\Delta$, SGRE vs CC Platt)} \\
\addlinespace[2pt]
CS & \scis{0.521}{0.519--0.524} & \scis{0.632}{0.630--0.635} & \scis{0.451}{0.448--0.454} & \scis{0.499}{0.497--0.502} & \scis{0.543}{0.541--0.546} & \scis{0.454}{0.451--0.457} & \scis{0.568}{0.565--0.571} & \scis{0.532}{0.529--0.536} \\
CC Platt & \scis{0.824}{0.822--0.826} & \scis{0.826}{0.824--0.828} & \scis{0.763}{0.760--0.766} & \scis{0.781}{0.779--0.783} & \scis{0.758}{0.756--0.760} & \scis{0.753}{0.750--0.755} & \scis{0.782}{0.780--0.785} & \scis{0.592}{0.588--0.595} \\
\ours SGRE & \scis{0.854}{0.852--0.856} & \scis{0.865}{0.863--0.866} & \scis{0.845}{0.843--0.847} & \scis{0.808}{0.806--0.810} & \scis{0.793}{0.791--0.795} & \scis{0.800}{0.798--0.802} & \scis{0.809}{0.807--0.812} & \scis{0.634}{0.630--0.637} \\
\cmidrule(l){2-9}
\ours $\Delta$ & \dlts{+0.030}{***} & \dlts{+0.039}{***} & \dlts{+0.082}{***} & \dlts{+0.027}{***} & \dlts{+0.035}{***} & \dlts{+0.047}{***} & \dlts{+0.027}{***} & \dlts{+0.042}{***} \\
\cmidrule{1-9}
\addlinespace[4pt]
\multicolumn{9}{l}{\textbf{Diagnostic AUC} $\uparrow$ ($\Delta$, SGRE vs CS)} \\
\addlinespace[2pt]
CS & \scis{0.711}{0.707--0.714} & \scis{0.706}{0.703--0.710} & \scis{0.637}{0.633--0.641} & \scis{0.540}{0.536--0.544} & \scis{0.525}{0.521--0.529} & \scis{0.521}{0.517--0.524} & \scis{0.624}{0.621--0.628} & \scis{0.484}{0.480--0.488} \\
\ours SGRE & \scis{0.763}{0.759--0.766} & \scis{0.766}{0.763--0.769} & \scis{0.763}{0.759--0.766} & \scis{0.601}{0.597--0.605} & \scis{0.600}{0.596--0.603} & \scis{0.618}{0.615--0.622} & \scis{0.683}{0.679--0.686} & \scis{0.586}{0.582--0.590} \\
\cmidrule(l){2-9}
\ours $\Delta$ & \dlts{+0.052}{***} & \dlts{+0.060}{***} & \dlts{+0.126}{***} & \dlts{+0.061}{***} & \dlts{+0.075}{***} & \dlts{+0.097}{***} & \dlts{+0.059}{***} & \dlts{+0.102}{***} \\
\cmidrule{1-9}
\addlinespace[4pt]
\multicolumn{9}{l}{\textbf{Brier score} $\downarrow$ ($\Delta$, SGRE vs best calibration)} \\
\addlinespace[2pt]
Temp. & \scis{0.2272}{0.2266--0.2278} & \scis{0.2047}{0.2040--0.2054} & \scis{0.2654}{0.2651--0.2656} & \scis{0.2645}{0.2641--0.2650} & \scis{0.2231}{0.2225--0.2238} & \scis{0.2375}{0.2372--0.2379} & \scis{0.2187}{0.2181--0.2193} & \scis{0.1639}{0.1631--0.1646} \\
Platt & \scis{0.1218}{0.1209--0.1226} & \scis{0.1258}{0.1249--0.1266} & \scis{0.1324}{0.1316--0.1333} & \scis{0.1421}{0.1413--0.1429} & \scis{0.1424}{0.1415--0.1432} & \scis{0.1422}{0.1414--0.1430} & \scis{0.1319}{0.1310--0.1327} & \scis{0.1411}{0.1402--0.1419} \\
Iso. & \scis{0.1210}{0.1201--0.1218} & \scis{0.1246}{0.1238--0.1255} & \scis{0.1308}{0.1300--0.1317} & \scis{0.1419}{0.1410--0.1427} & \scis{0.1423}{0.1415--0.1432} & \scis{0.1421}{0.1412--0.1429} & \scis{0.1315}{0.1306--0.1323} & \scis{0.1427}{0.1419--0.1435} \\
\ours
SGRE & \scis{0.1144}{0.1135--0.1152} & \scis{0.1138}{0.1130--0.1146} & \scis{0.1149}{0.1141--0.1157} & \scis{0.1381}{0.1372--0.1389} & \scis{0.1380}{0.1372--0.1388} & \scis{0.1366}{0.1358--0.1374} & \scis{0.1280}{0.1271--0.1288} & \scis{0.1393}{0.1385--0.1401} \\
\cmidrule(l){2-9}
\ours
$\Delta$ & \dlts{$-$0.0066}{***} & \dlts{$-$0.0108}{***} & \dlts{$-$0.0159}{***} & \dlts{$-$0.0038}{***} & \dlts{$-$0.0043}{***} & \dlts{$-$0.0055}{***} & \dlts{$-$0.0035}{***} & \dlts{$-$0.0018}{***} \\
\botrule
\end{tabular}
\end{table}

\subsection{Diagnostic discrimination}\label{sec:res_diagnostic}

With the inferred features, SGRE improved the diagnostic performance of every VLM. The refined probabilities increased the mean diagnostic AUC over CS by 0.02--0.13 for the medical and by 0.02--0.19 for the general-purpose VLMs, by 0.088 on MIMIC-CXR and 0.079 on CheXpert when averaged over the eight VLMs (Table~\ref{tab:auc}). The improvement was significant in 64 of 66 model--finding pairs of the medical and in 91 of 110 pairs of the general-purpose VLMs (Table~\ref{stab:disease_auc}). The diagnostic AUC was significantly lower than that of CS in only two pairs, both for fracture on MIMIC-CXR.

\begin{figure}[pos=t]
\centering
\includegraphics[width=\linewidth]{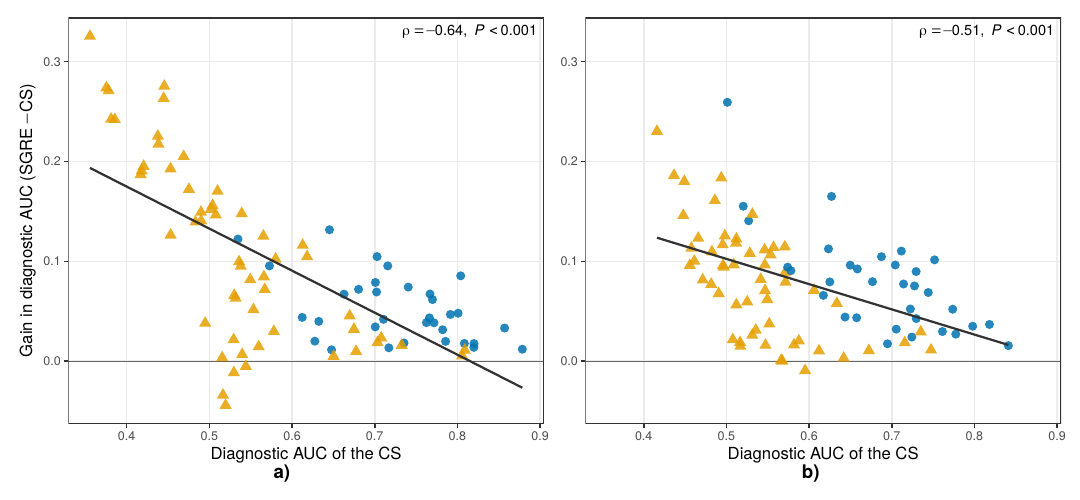}
\caption{\textbf{Gain in diagnostic AUC as a function of the baseline.} Gain in diagnostic AUC of the refined diagnostic probability of semantically grounded reliability estimation (SGRE) over the confidence score (CS), plotted against the diagnostic AUC of CS, for each of the 88 model--finding pairs on \textbf{a)} MIMIC-CXR and \textbf{b)} CheXpert. Lines show least-squares linear fits, and Spearman's $\rho$ is given in each panel. \medsym\ Medical VLMs, \gensym\ general-purpose VLMs.}
\label{fig:disease}
\end{figure}

The weaker CS was, the larger was the gain of SGRE (Spearman's $\rho$ between the gain and the diagnostic AUC of CS, $-0.64$ on MIMIC-CXR and $-0.51$ on CheXpert, both $P<0.001$, Fig.~\ref{fig:disease}). The gain reached 0.19 for LLaVA and 0.13 for MG-1.5. As a result, the difference in diagnostic AUC between the best and the worst VLM narrowed from 0.34 to 0.18 on MIMIC-CXR and from 0.23 to 0.18 on CheXpert.

\subsection{Accuracy of the refined probabilities}\label{sec:res_brier}

Better diagnostic discrimination did not come at the cost of the accuracy of probabilities. The refined diagnostic probabilities with SGRE achieved better Brier scores than CS after temperature scaling, Platt scaling and isotonic regression for every VLM on both datasets (Table~\ref{tab:auc}). Compared with the best calibration method, the Brier score decreased by 0.006--0.016 for the medical and by 0.002--0.008 for the general-purpose VLMs, a difference that was significant for all eight VLMs on both datasets. Per finding, it was significantly lower than after Platt scaling and after isotonic regression in 65 of 66 model--finding pairs of the medical VLMs, and in 87 and 91 of 110 pairs of the general-purpose VLMs, respectively, and in no pair significantly higher (Table~\ref{stab:brier}). Temperature scaling, which has only one parameter, could not correct CS, so that the refined diagnostic probabilities were significantly more accurate in all 176 model--finding pairs.

\section{Failure-mode analysis}\label{sec:failure}

Next, we examined where SGRE gains over calibration. Section~\ref{sec:failure_method} describes how we identified the situations where SGRE improved most over Platt scaling, and Section~\ref{sec:res_failure} reports them. In this paper, we report descriptive statistics of the detected failure modes, while their in-depth analysis is left to future work.

\subsection{Approach}\label{sec:failure_method}

A failure mode is a situation in which calibrated CS misjudges the reliability of a prediction. We describe such a situation by a single feature value reported by the VLM, together with the studies in which the VLM reported it. A feature value counts as a failure mode if, in these studies, the refined diagnostic probability $s$ improved over CS after Platt scaling $s_{\mathrm{Platt}}$ substantially and significantly more than in all other studies.

For each study--finding pair, the improvement was measured as
\begin{equation}
\Delta = (y - s_{\mathrm{Platt}})^2 - (y - s)^2,
\end{equation}
the reduction in squared error, which is the contribution of a single study to the Brier score, so that its mean over a group of studies is the reduction in Brier score within that group. Unlike the AUC, which compares pairs of studies, it can be attributed to each study, and it is positive if $s$ was closer to the truth than $s_{\mathrm{Platt}}$.

We identified failure modes with Slice Finder \cite{8731353}, which divides the data into subgroups, called slices, and searches for those where a per-study score, here $\Delta$, is substantially larger than in the rest. Because findings may fail in different situations and VLMs may fail differently, the analysis was performed separately for each VLM, dataset and finding. Each feature value defined a slice. For example, the studies where the VLM reported \textit{chest tube: presence = present} formed one slice, and those where it reported \textit{chest tube: presence = absent} another. Slices with fewer than 100 studies, or fewer than 100 outside them, were not evaluated.

A slice was compared with all other studies by two criteria that had to be met on both datasets. First, the improvement had to be larger in the slice, with an effect size
\begin{equation}
\mathrm{ES} = \frac{\bar{\Delta}_{\mathrm{slice}} - \bar{\Delta}_{\mathrm{rest}}}{\sqrt{(\sigma^2_{\mathrm{slice}} + \sigma^2_{\mathrm{rest}})/2}},
\end{equation}
where $\bar{\Delta}$ denotes the mean improvement and $\sigma^2$ its variance in the slice and in all other studies, of at least 0.2, corresponding to a small effect. Second, as in Slice Finder, this difference had to be significant in a one-sided Welch $t$-test, with false discoveries controlled by $\alpha$-investing. It tests the slices in order of their effect size and adapts the significance level, starting at 0.05, after each test. Unlike the original method, we tested single feature values rather than their combinations. Single values already yield several hundred slices for each VLM, dataset and finding, enough for a descriptive analysis of failure modes, whereas combinations would multiply this number by orders of magnitude.

\subsection{Failure modes}\label{sec:res_failure}

\begin{figure}[pos=t]
\centering
\includegraphics[width=\linewidth]{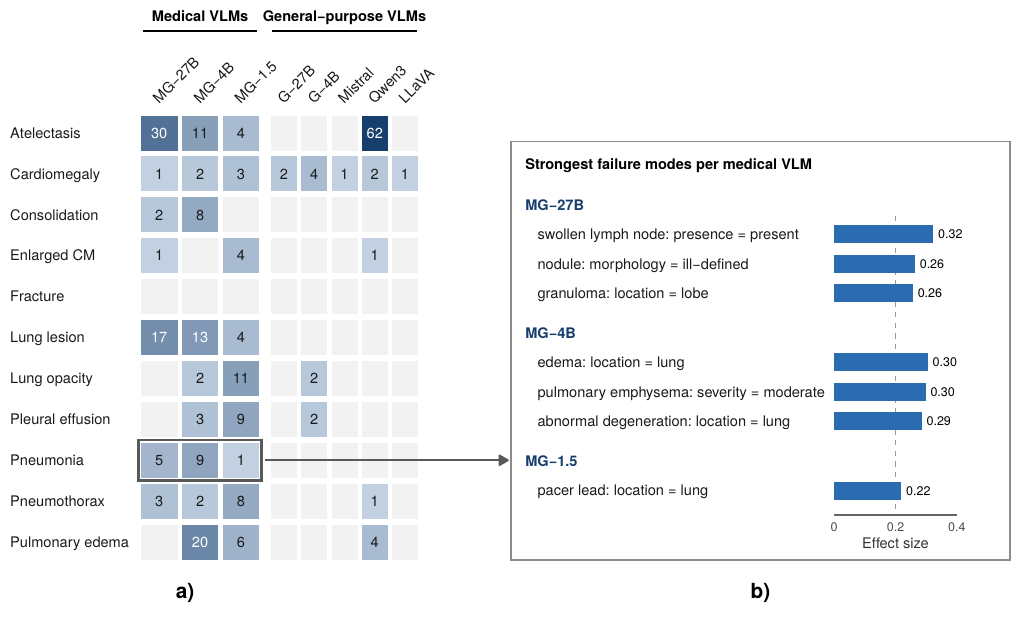}
\caption{\textbf{Failure modes of the confidence score.} \textbf{a)} Number of feature values, per finding and VLM, in whose studies the refined diagnostic probabilities of semantically grounded reliability estimation (SGRE) improved over Platt scaling more than in all other studies, with an effect size of at least 0.2 and significantly on both datasets (Section~\ref{sec:failure_method}). Grey boxes, no failure mode. No failure modes were found for fracture. \textbf{b)} The strongest failure modes of the medical VLMs for pneumonia, at most three per VLM, with their effect size averaged over the two datasets. CM, cardiomediastinum.}
\label{fig:failure_counts}
\end{figure}

Across all VLMs and findings, 261 failure modes were found (Fig.~\ref{fig:failure_counts}a). Most covered a small share of the studies of a finding, a median of 420 of 20,000 (2.1\%) for MIMIC-CXR and of 379 (1.9\%) for CheXpert, so that failure modes described specific situations rather than broad subgroups. They occurred in 10 of the 11 findings, with none for fracture. Most were found for the medical VLMs, MG-4B (70), MG-27B (59) and MG-1.5 (50), and for Qwen3 (70), 62 of them for atelectasis. For G-27B, G-4B, Mistral and LLaVA, only one to eight failure modes were found, although the refined probabilities improved their predictions overall (Table~\ref{tab:auc}). For these VLMs, the improvement over Platt scaling was thus spread over many studies rather than concentrated in particular situations.

Most failure modes were specific to a single VLM. Of the 261, 227 (87\%) were found for one VLM only, and no feature value was a failure mode for more than two VLMs of the same finding (Table~\ref{stab:failure_modes}). Pneumonia illustrates this. All 15 of its failure modes belonged to the medical VLMs, and none was shared between two of them (Fig.~\ref{fig:failure_counts}b). Platt scaling misjudged the reliability of pneumonia predictions most in studies where MG-27B reported \textit{swollen lymph nodes}, \textit{ill-defined nodules} or \textit{granulomas}, where MG-4B reported \textit{pulmonary edema}, \textit{moderate emphysema} or \textit{abnormal degeneration of the lung}, and where MG-1.5 reported a \textit{pacer lead}.

\begin{table}[pos=t]
\caption{\textbf{Strongest failure modes per finding.} For each finding, the two failure modes with the largest effect size, chosen over all VLMs. No failure modes were found for fracture. ES, effect size of the improvement in squared error relative to all other studies, averaged over the two datasets. $\Delta$BS, reduction in Brier score of semantically grounded reliability estimation (SGRE) relative to Platt scaling in the studies where the VLM reported the feature value and in all other studies. VLM names are abbreviated as in Table~\ref{tab:models}. CM, cardiomediastinum.}
\label{tab:failure_modes}
\centering
\footnotesize
\setlength{\tabcolsep}{2.5pt}
\begin{tabular}{@{}ll>{\raggedright\arraybackslash\hangindent=1em\hangafter=1}p{0.46\textwidth}rcc@{}}
\toprule
 & & & & \multicolumn{2}{c}{$\Delta$BS, failure mode/other studies} \\
\cmidrule(l){5-6}
Finding & VLM & Feature value & ES & MIMIC-CXR & CheXpert \\
\midrule
Atelectasis & MG-4B & abnormal degeneration: location = lung & 0.65 & 0.137/0.021 & 0.097/0.013 \\
 & MG-27B & abnormally opaque structure morphologic abnormality: region = middle & 0.64 & 0.163/0.018 & 0.074/0.011 \\
\addlinespace[2pt]
Cardiomegaly & MG-27B & density: location = heart & 0.61 & 0.057/0.011 & 0.155/0.014 \\
 & MG-1.5 & peripherally inserted central catheter: tip position = proximal SVC & 0.42 & 0.076/0.019 & 0.096/0.014 \\
\addlinespace[2pt]
Consolidation & MG-4B & volume loss: location = lobe & 0.40 & 0.044/0.005 & 0.063/0.005 \\
 & MG-4B & pulmonary edema: laterality = right & 0.35 & 0.064/0.005 & 0.039/0.005 \\
\addlinespace[2pt]
Enlarged CM & MG-27B & density: location = heart & 0.52 & 0.051/0.008 & 0.143/0.012 \\
 & MG-1.5 & peripherally inserted central catheter: tip position = proximal SVC & 0.38 & 0.062/0.018 & 0.100/0.016 \\
\addlinespace[2pt]
Lung lesion & MG-27B & swollen lymph node: presence = present & 0.53 & 0.050/0.001 & 0.102/0.002 \\
 & MG-4B & opacification: morphology = nodular & 0.52 & 0.080/0.002 & 0.089/0.002 \\
\addlinespace[2pt]
Lung opacity & MG-1.5 & hemidiaphragm elevation: presence = absent & 0.56 & 0.117/0.040 & 0.221/0.044 \\
 & MG-1.5 & lung abnormality: presence = absent & 0.47 & 0.076/0.037 & 0.231/0.041 \\
\addlinespace[2pt]
Pleural effusion & G-4B & hilar contour: presence = absent & 0.35 & 0.036/0.014 & 0.055/0.009 \\
 & MG-1.5 & atelectasis: location = basal segment of lung & 0.34 & 0.106/0.033 & 0.115/0.047 \\
\addlinespace[2pt]
Pneumonia & MG-27B & swollen lymph node: presence = present & 0.32 & 0.027/0.002 & 0.036/0.001 \\
 & MG-4B & edema: location = lung & 0.30 & 0.032/0.004 & 0.025/0.002 \\
\addlinespace[2pt]
Pneumothorax & MG-27B & hila: presence = absent & 0.36 & 0.028/0.002 & 0.075/0.004 \\
 & MG-4B & opacification: morphology = spiculated & 0.34 & 0.041/0.002 & 0.046/0.005 \\
\addlinespace[2pt]
Pulmonary edema & MG-1.5 & edema: severity = mild & 0.46 & 0.132/0.012 & 0.102/0.027 \\
 & MG-1.5 & pulmonary vascular congestion: severity = mild & 0.37 & 0.100/0.010 & 0.077/0.026 \\
\botrule
\end{tabular}
\end{table}

For all findings, Table~\ref{tab:failure_modes} lists the two strongest failure modes over all VLMs, showing by how much the Brier score was reduced in studies where the VLM reported the feature value and in all other studies. For lung lesion, for instance, SGRE reduced the Brier score of MG-27B relative to Platt scaling by 0.050 on MIMIC-CXR and 0.102 on CheXpert in studies where the model reported \textit{swollen lymph nodes}, compared with 0.001 and 0.002 in all other studies. We also observed that the same failure mode of a VLM may recur across findings. Examples are \textit{swollen lymph nodes} reported by MG-27B in lung lesion and pneumonia, a \textit{density at the heart} reported by MG-27B in cardiomegaly and enlarged cardiomediastinum, and a \textit{catheter tip in the proximal superior vena cava} reported by MG-1.5 in the same two findings.

\section{Discussion}\label{sec:discussion}

Zero-shot VLMs can be asked about any finding, but their predictions are error-prone, and their CS does not show when they are wrong. We showed that the model's own clinical description of the image provides the information needed to estimate the reliability of its predictions and to refine them, without the need for additional patient data or manual annotation. The reliability estimate of SGRE identified incorrect predictions significantly better than CC Platt, and the refined diagnostic probabilities discriminated significantly better than CS and were significantly more accurate than its calibrated versions, for all eight VLMs and in both datasets.

\subsection{Frequent positive predictions limit the confidence score}\label{sec:disc_cs}

CS failed largely because of the prediction behavior of the VLMs. Apart from LLaVA, which rarely reported any finding, every model predicted most findings more often than they occurred, many at least twice as often (Table~\ref{tab:behavior}). MG-1.5 was the extreme case. On CheXpert, it reported each finding in 80--98\% of studies, from rare ones like fracture to common ones like lung opacity, and only 17\% of its cardiomegaly predictions were confirmed by the reference labels. Additionally, the models were overconfident. MG-27B, for example, gave its positive predictions on MIMIC-CXR a mean confidence of 0.94, although only 31\% of them were correct. This bias towards answering yes is a known weakness of VLMs faced with binary questions \cite{li2023evaluating}, and CS mirrors it rather than the content of the image.

\begin{table}[pos=t]
\caption{\textbf{Prediction behavior of the VLMs.} Prevalence (Prev.) of each finding according to the reference labels and percentage of the 20,000 studies of each dataset that each VLM predicted as positive. Values in red mark positive rates of at least twice the prevalence. VLM names are abbreviated as in Table~\ref{tab:models}. CM, cardiomediastinum.}
\label{tab:behavior}
\centering
\footnotesize
\setlength{\tabcolsep}{4pt}
\renewcommand{\arraystretch}{1.08}
\definecolor{overred}{RGB}{180,50,40}
\newcommand{\hi}{\color{overred}}
\begin{tabular}{@{}lr@{\hspace{6pt}}ccc@{\hspace{6pt}}ccccc@{}}
\toprule
 & & \multicolumn{8}{c}{Studies predicted as positive (\%)} \\
\cmidrule(l){3-10}
 & & \multicolumn{3}{c}{Medical VLMs} & \multicolumn{5}{c}{General-purpose VLMs} \\
\cmidrule(lr){3-5}\cmidrule(l){6-10}
Finding & Prev.\ (\%) & MG-27B & MG-4B & MG-1.5 & G-27B & G-4B & Mistral & Qwen3 & LLaVA \\
\midrule
\multicolumn{10}{c}{\textbf{MIMIC-CXR}} \\
\addlinespace[2pt]
Atelectasis & 34.2 & \hi 86 & 62 & \hi 72 & \hi 89 & 16 & \hi 100 & 24 & 1 \\
Cardiomegaly & 24.8 & \hi 73 & \hi 59 & \hi 96 & \hi 97 & 7 & \hi 76 & \hi 61 & 17 \\
Consolidation & 12.8 & \hi 46 & \hi 37 & \hi 62 & \hi 77 & \hi 58 & \hi 96 & \hi 38 & 1 \\
Enlarged\ CM & 19.5 & 38 & 29 & \hi 90 & \hi 88 & 14 & \hi 97 & \hi 67 & 12 \\
Fracture & 3.4 & \hi 10 & 4 & \hi 45 & \hi 50 & \hi 21 & \hi 28 & 3 & 0 \\
Lung lesion & 8.4 & \hi 49 & \hi 50 & \hi 65 & \hi 57 & \hi 38 & \hi 60 & \hi 30 & \hi 37 \\
Lung opacity & 47.5 & 71 & 83 & 82 & 93 & 74 & \hi 99 & 65 & 9 \\
Pleural effusion & 27.0 & 46 & \hi 56 & \hi 64 & \hi 83 & \hi 58 & \hi 99 & 20 & 34 \\
Pneumonia & 9.6 & \hi 44 & \hi 49 & \hi 64 & \hi 77 & \hi 59 & \hi 97 & \hi 45 & 10 \\
Pneumothorax & 4.3 & 4 & \hi 11 & \hi 65 & \hi 58 & \hi 47 & \hi 82 & \hi 19 & 4 \\
Pulmonary edema & 18.0 & 34 & \hi 37 & \hi 72 & \hi 80 & 35 & \hi 86 & \hi 47 & $<$1 \\
\addlinespace
\midrule
\multicolumn{10}{c}{\textbf{CheXpert}} \\
\addlinespace[2pt]
Atelectasis & 34.2 & \hi 97 & 62 & \hi 91 & 67 & 10 & \hi 97 & 31 & $<$1 \\
Cardiomegaly & 16.9 & \hi 90 & \hi 64 & \hi 98 & \hi 93 & 5 & \hi 52 & \hi 82 & 4 \\
Consolidation & 17.7 & \hi 66 & 33 & \hi 87 & \hi 49 & \hi 45 & \hi 70 & \hi 43 & $<$1 \\
Enlarged\ CM & 15.2 & \hi 58 & \hi 34 & \hi 96 & \hi 74 & 17 & \hi 88 & \hi 86 & 2 \\
Fracture & 4.7 & \hi 24 & 8 & \hi 80 & \hi 49 & \hi 27 & \hi 13 & 2 & 0 \\
Lung lesion & 4.9 & \hi 71 & \hi 49 & \hi 89 & \hi 36 & \hi 25 & \hi 29 & \hi 25 & \hi 13 \\
Lung opacity & 65.7 & 89 & 89 & 95 & 73 & 58 & 92 & 76 & 2 \\
Pleural effusion & 46.4 & 64 & 64 & 89 & 59 & 52 & \hi 93 & 29 & 11 \\
Pneumonia & 5.9 & \hi 61 & \hi 47 & \hi 89 & \hi 52 & \hi 43 & \hi 67 & \hi 51 & 2 \\
Pneumothorax & 10.6 & 9 & \hi 24 & \hi 90 & \hi 34 & \hi 37 & \hi 39 & \hi 26 & 1 \\
Pulmonary edema & 30.6 & 51 & 40 & \hi 91 & \hi 63 & 30 & \hi 65 & 59 & $<$1 \\
\botrule
\end{tabular}
\end{table}

CC Platt partly compensates for this behavior by assigning each prediction the error rate of its predicted class, which explains its large improvement in correctness AUC over CS. However, it treats all predictions of a class alike. SGRE, in contrast, distinguishes within a class between predictions whose description by the VLM supports them and those whose description does not, so that its advantage over CC Platt reflects information at the level of the individual study. How the meta-model uses the description is analyzed in Section~\ref{sec:noise}.

\subsection{Noisy features remain informative}\label{sec:noise}

\begin{figure}[pos=t]
\centering
\includegraphics[width=0.5\linewidth]{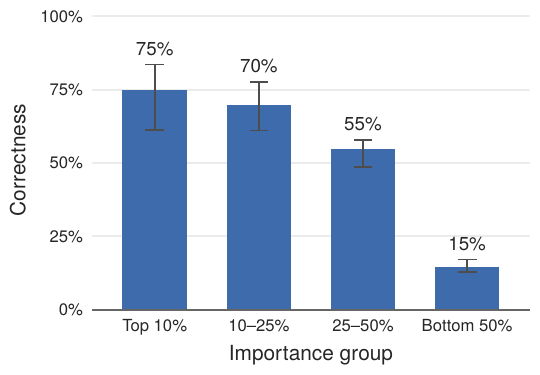}
\caption{\textbf{Correctness of the feature values used by the meta-model, by their importance.} For each target finding, the feature values used by the meta-model of MedGemma-27B (MG-27B) were grouped by their importance into the 10\% most important, the next 15\%, the next 25\% and the least important 50\%. Importance is the variable importance of random forest (RF), a weighted count of how often the meta-model uses a feature value to split the studies. Correctness is how often MG-27B agreed with the report on the feature value. Bars, mean over the 11 target findings. Whiskers, lowest and highest target finding.}
\label{fig:imp_cor}
\end{figure}

RF improved the predictions of every VLM, although the VLM does not always infer the features correctly. To show how RF achieves that, we compared the importance of each feature value with its correctness for MG-27B on MIMIC-CXR (Fig.~\ref{fig:imp_cor}). Importance is the variable importance of RF, a weighted count of how often it uses a feature value to split the studies. It was measured on the 20{,}000 evaluation studies. Correctness of the feature value is how often MG-27B agreed with the report on it, and was measured on the 10{,}000 construction studies. Overall, only 58\% of the inferred feature values (76\% of presence values and 28\% of other attribute values) were correct. 

We found that importance and correctness were strongly positively correlated for all 11 target findings (mean Spearman $\rho = 0.70$, range 0.65--0.73, all $P < 0.001$ after Holm correction). For example, the 10\% most important feature values were correct in 75\% of the cases, while the least important half were correct in only 15\% (Fig.~\ref{fig:imp_cor}). This suggests that RF learns to rely on the more accurately inferred feature values when estimating the reliability of a prediction.

Additionally, we found that RF gave higher importance to findings that are semantically related to the target finding. We tested this with the disease hierarchy of CheXpert \cite{irvin2019chexpert}. According to it, cardiomegaly is a special case of enlarged cardiomediastinum, so the presence of cardiomegaly implies the presence of enlarged cardiomediastinum. Likewise, pneumonia implies consolidation, while atelectasis, pulmonary edema, lung lesion, consolidation and pneumonia imply lung opacity. Findings related in the hierarchy always ranked among the 27\% most important (median rank 10). For example, the features describing cardiomegaly were the most important for estimating the correctness of enlarged cardiomediastinum predictions. Likewise, the pneumonia features were the most important for consolidation predictions, and the lung opacity features ranked third for atelectasis predictions.

\subsection{Failure modes}\label{sec:disc_failure}

The failure modes also reflect relations between findings. Some describe entities that may accompany the target finding, such as \textit{swollen lymph nodes}. Others can contradict the model's own prediction, such as reporting \textit{no lung abnormality} while assessing \textit{lung opacity}, which may indicate an inconsistent or hallucinated perception of the image and thus an unreliable prediction.

Because we required each failure mode to occur on both datasets, the failure modes reflect properties of the models rather than of one dataset. Overall, since all VLMs answer the same clinical questions, their failure modes can be compared directly and provide, for each model, a list of situations in which its CS, even after calibration, should be treated more cautiously.

\subsection{Practical use}\label{sec:disc_practical}

Several properties make the approach practical beyond the setting of this study. The features transferred to a second dataset without adaptation. This is plausible, because the vocabulary of CXR reports is largely standardized, and it means that the feature space needs to be constructed only once. Because the features are inferred from the images, the approach also does not depend on the reports of a specific dataset where it is applied, or on their language. Where protocols or local practice differ, for example in the devices in use, the schema can be extended with the corresponding entities without changing the approach. The feature space is also independent of the VLM, so that new models can be evaluated with it as they become available. Additionally, SGRE is not tied to a particular meta-model. Any model that takes the feature values and CS as input can estimate the reliability, and the gains did not depend on this choice (Appendix~\ref{app:ablations}). Gradient-boosted trees performed slightly better than RF for every VLM on both datasets, and ridge-penalized logistic regression was weaker but still improved on CS for nearly all VLMs. Excluding CS from the input of RF changed the diagnostic AUC by at most 0.01, so that the information came almost entirely from the features.

\subsection{Limitations}\label{sec:limitations}

Several limitations define the scope of this study and point to next steps. First, the reference labels were derived automatically from the reports by medgemma-27b-text-it, with uncertain findings treated as absent. LLM-based labelers perform as well as or better than established report labelers \cite{dorfner2024comparing}, but their potential errors propagate to both the training of the meta-model and the evaluation. Second, the results of medical VLMs should be interpreted with two caveats. The medical VLMs were trained on MIMIC-CXR, and both the reference labels and the feature space were derived with medgemma-27b-text-it, a model of the same family, which could favor these VLMs. The large and consistent gains on CheXpert suggest that these factors do not explain the gains for the medical VLMs, but they cannot be ruled out entirely.

Third, both datasets are retrospective and originate from academic medical centers in the United States. The meta-model was fitted on each dataset separately. Applying a meta-model trained on one dataset to another, and evaluating the approach prospectively, are the natural next steps.

Fourth, the meta-model requires labeled studies for training, which our approach derives automatically from routine reports. With such labels, a classifier could also be trained directly on the images and might discriminate better, but it would replace the VLM rather than make its predictions trustworthy and would lose the clinical interpretability of the features. Fifth, each finding and each entity was queried with a single prompt. Because VLM outputs can depend on the wording of a question, alternative formulations may make the inferred feature values more robust. Finally, the analysis of noisy features (Section~\ref{sec:noise}) was performed for MG-27B on MIMIC-CXR only, which may limit the generalization of its conclusions to other VLMs and datasets.

\section{Conclusion}\label{sec:conclusion}

Overall, the clinical features that a frozen VLM infers from an image carry information about the reliability of its predictions that CS does not capture. SGRE can exploit this information, because it learns how the features and CS jointly relate to the correctness of a prediction. Although the inferred features are noisy, our analysis of MedGemma-27B suggests that the meta-model relies most on feature values that were inferred more correctly and, in line with the disease hierarchy, on clinically related findings. The resulting reliability estimate identified incorrect predictions significantly better than CC Platt, the refined diagnostic probabilities were significantly more discriminating than CS and more accurate than its calibrated versions, and their corrections could be traced to model-specific failure modes. Because the approach requires only the images at inference and a feature space defined once, it can be applied to new VLMs as they become available and extended to other imaging modalities.

\appendix
\counterwithin{table}{section}
\section{Supplementary tables}\label{app:tables}
\begin{landscape}
{\footnotesize
\setlength{\tabcolsep}{4pt}
\renewcommand{\arraystretch}{1.18}
\begin{longtable}{@{}L{4.3cm}L{2.0cm}L{10.6cm}@{}}
\caption{\textbf{Annotation schema.} Relations that each entity may take, with their value type and allowed values. Each report is represented as a set of triples of the form entity:relation=value, for example \emph{pleural effusion}:\rel{hasLaterality}=\emph{left}. $^{\dagger}$Not used in the feature space.}
\label{stab:schema_supplementary}\\
\toprule
Relation & Type & Allowed values \\
\midrule
\endfirsthead
\multicolumn{3}{@{}l}{\textit{Supplementary Table \thetable\ continued}}\\
\toprule
Relation & Type & Allowed values \\
\midrule
\endhead
\midrule
\multicolumn{3}{r@{}}{\textit{continued on next page}}\\
\endfoot
\bottomrule
\endlastfoot
\grp{Study}
\rel{hasAcquisitionMode} & closed & portable, standard \\
\rel{hasProjection} & closed & AP, PA, decubitus, lateral, lordotic, oblique \\
\rel{hasPatientPosition} & closed & semi-erect, sitting upright, supine, upright \\
\rel{hasObservation} & open & Observation (any radiographic finding) \\
\rel{hasDevice} & open & Device (any line, tube, catheter, implant or hardware) \\
\addlinespace
\grp{Observation}
\rel{hasPresence} & closed & absent, present, uncertain \\
\rel{hasLaterality} & closed & left, right, bilateral, unilateral, midline \\
\rel{hasDistribution} & closed & focal, multifocal, patchy, diffuse \\
\end{longtable}
}
\end{landscape}

{\footnotesize
\setlength{\tabcolsep}{4pt}
\renewcommand{\arraystretch}{1.1}
\begin{longtable}{@{}L{0.25\textwidth}L{0.14\textwidth}L{0.55\textwidth}@{}}
\caption{\textbf{Feature space.} All 368 attributes of 177 entities with the values from which the VLM selects at inference.}\label{stab:features}\\
\toprule
Entity & Relation & Allowed values \\
\midrule
\endfirsthead
\multicolumn{3}{@{}l}{\textit{Supplementary Table \thetable\ continued}}\\
\toprule
Entity & Relation & Allowed values \\
\midrule
\endhead
\midrule
\multicolumn{3}{r@{}}{\textit{continued on next page}}\\
\endfoot
\bottomrule
\endlastfoot
congestive heart failure & presence & absent, present, uncertain \\
 & severity & marked, mild, minimal, moderate, severe \\
\addlinespace[2pt]
nasogastric tube & presence & absent, present, uncertain \\
 & location & Bronchial tree, abdoman, below diaphragm, body of stomach, chest, esophagogastric junction, esophagus, gastric fundus, gastroesophageal junction, gastrointestinal tract structure, hiatal hernia, main stem bronchu, mediastinum, mid esophagus, nasogastric tube, ng tube tip, oropharyngeal, respiratory diaphragm, stomach, structure of hemidiaphragm, study context \\
 & tip position & abdoman, antrum of the stomach, below diaphragm, body of stomach, cardia of stomach, duodenum, esophagogastric junction, esophagus, gastric fundus, gastroduodenal junction, gastroesophageal junction, main stem bronchu, ng tube tip, quadrant, respiratory diaphragm, stomach, structure of carina, subdiaphragmatic region, superior vena cava structure \\
\addlinespace[2pt]
nodule of lung & presence & absent, present, uncertain \\
 & laterality & bilateral, left, midline, right, unilateral \\
 & region & central, lower, middle, peripheral, upper \\
\end{longtable}
}

{\footnotesize
\setlength{\tabcolsep}{4pt}
\renewcommand{\arraystretch}{1.05}
\begin{longtable}{lcccccccc}
\caption{\textbf{Correctness AUC per finding on MIMIC-CXR and CheXpert.} AUC for separating correct from incorrect predictions, for the confidence score (CS), class-conditional Platt scaling (CC Platt) and the reliability estimate of SGRE (ours) with different meta-models: a random forest (RF), the random forest without CS as input (RF w/o CS), gradient-boosted trees (XGB) and ridge-penalized logistic regression (Ridge). $^{*}$, $^{**}$, $^{***}$ significantly higher and $^{\dagger}$, $^{\dagger\dagger}$, $^{\dagger\dagger\dagger}$ significantly lower than CC Platt at $P<0.05$, $P<0.01$ and $P<0.001$ (paired DeLong test with Holm correction across the 88 model--finding pairs of each dataset, separately for each method).}\label{stab:correctness_auc}\\
\toprule
 & \multicolumn{3}{c}{Medical VLMs} & \multicolumn{5}{c}{General-purpose VLMs} \\
\cmidrule(lr){2-4}\cmidrule(l){5-9}
Method & MG-27B & MG-4B & MG-1.5 & G-27B & G-4B & Mistral & Qwen3 & LLaVA \\
\midrule
\endfirsthead
\multicolumn{9}{l}{\textit{Supplementary Table \thetable\ continued}}\\
\toprule
 & \multicolumn{3}{c}{Medical VLMs} & \multicolumn{5}{c}{General-purpose VLMs} \\
\cmidrule(lr){2-4}\cmidrule(l){5-9}
Method & MG-27B & MG-4B & MG-1.5 & G-27B & G-4B & Mistral & Qwen3 & LLaVA \\
\midrule
\endhead
\midrule
\multicolumn{9}{r}{\textit{continued on next page}}\\
\endfoot
\bottomrule
\endlastfoot
\multicolumn{9}{c}{\textbf{MIMIC-CXR}} \\*
\addlinespace[2pt]
\multicolumn{9}{l}{\textit{Atelectasis}} \\* \addlinespace[2pt]
CS & 0.51\sig{\dagger\dagger\dagger}	 & 0.58\sig{\dagger\dagger\dagger}	 & 0.43\sig{\dagger\dagger\dagger}	 & 0.46\sig{\dagger\dagger\dagger}	 & 0.49\sig{\dagger\dagger\dagger}	 & 0.44\sig{\dagger\dagger\dagger}	 & 0.67\sig{\dagger\dagger\dagger}	 & 0.39\sig{\dagger\dagger\dagger}	 \\*
CC Platt & 0.74\sig{} & 0.73\sig{} & 0.71\sig{} & 0.57\sig{} & 0.64\sig{} & 0.56\sig{} & 0.68\sig{} & 0.62\sig{} \\*
\oursrule \ours \multicolumn{9}{l}{\textbf{SGRE (ours)}} \\* \ours RF & 0.80\sig{***}	 & 0.80\sig{***}	 & 0.81\sig{***}	 & 0.68\sig{***}	 & 0.70\sig{***}	 & 0.66\sig{***}	 & 0.72\sig{***}	 & 0.63\sig{***}	 \\*
\ours RF w/o CS & 0.80\sig{***}	 & 0.80\sig{***}	 & 0.81\sig{***}	 & 0.68\sig{***}	 & 0.70\sig{***}	 & 0.66\sig{***}	 & 0.71\sig{***}	 & 0.62\sig{} \\*
\ours XGB & 0.80\sig{***}	 & 0.80\sig{***}	 & 0.81\sig{***}	 & 0.69\sig{***}	 & 0.70\sig{***}	 & 0.67\sig{***}	 & 0.72\sig{***}	 & 0.63\sig{***}	 \\
\end{longtable}
}
{\footnotesize
\setlength{\tabcolsep}{4pt}
\renewcommand{\arraystretch}{1.05}
\begin{longtable}{lcccccccc}
\caption{\textbf{Diagnostic AUC per finding on MIMIC-CXR and CheXpert.} Diagnostic AUC of the confidence score (CS) and of the refined diagnostic probabilities of SGRE (ours) with different meta-models: a random forest (RF), the random forest without CS as input (RF w/o CS), gradient-boosted trees (XGB) and ridge-penalized logistic regression (Ridge). $^{*}$, $^{**}$, $^{***}$ significantly higher and $^{\dagger}$, $^{\dagger\dagger}$, $^{\dagger\dagger\dagger}$ significantly lower than CS at $P<0.05$, $P<0.01$ and $P<0.001$ (paired DeLong test with Holm correction across the 88 model--finding pairs of each dataset, separately for each method).}
\label{stab:disease_auc}\\
\toprule
 & \multicolumn{3}{c}{Medical VLMs} & \multicolumn{5}{c}{General-purpose VLMs} \\
\cmidrule(lr){2-4}\cmidrule(l){5-9}
Method & MG-27B & MG-4B & MG-1.5 & G-27B & G-4B & Mistral & Qwen3 & LLaVA \\
\midrule
\endfirsthead
\multicolumn{9}{l}{\textit{Supplementary Table \thetable\ continued}}\\
\toprule
 & \multicolumn{3}{c}{Medical VLMs} & \multicolumn{5}{c}{General-purpose VLMs} \\
\cmidrule(lr){2-4}\cmidrule(l){5-9}
Method & MG-27B & MG-4B & MG-1.5 & G-27B & G-4B & Mistral & Qwen3 & LLaVA \\
\midrule
\endhead
\midrule
\multicolumn{9}{r}{\textit{continued on next page}}\\
\endfoot
\bottomrule
\endlastfoot
\multicolumn{9}{c}{\textbf{MIMIC-CXR}} \\*
\addlinespace[2pt]
\multicolumn{9}{l}{\textit{Atelectasis}} \\* \addlinespace[2pt]
CS & 0.702\sig{} & 0.701\sig{} & 0.645\sig{} & 0.502\sig{} & 0.439\sig{} & 0.438\sig{} & 0.670\sig{} & 0.386\sig{} \\*
\oursrule \ours \multicolumn{9}{l}{\textbf{SGRE (ours)}} \\* \ours RF & 0.772\sig{***} & 0.780\sig{***} & 0.777\sig{***} & 0.654\sig{***} & 0.656\sig{***} & 0.663\sig{***} & 0.715\sig{***} & 0.628\sig{***} \\*
\ours RF w/o CS & 0.771\sig{***} & 0.778\sig{***} & 0.777\sig{***} & 0.653\sig{***} & 0.656\sig{***} & 0.662\sig{***} & 0.711\sig{***} & 0.614\sig{***} \\*
\ours XGB & 0.774\sig{***} & 0.781\sig{***} & 0.779\sig{***} & 0.657\sig{***} & 0.656\sig{***} & 0.669\sig{***} & 0.718\sig{***} & 0.632\sig{***} \\*
\ours Ridge & 0.768\sig{***} & 0.772\sig{***} & 0.775\sig{***} & 0.643\sig{***} & 0.652\sig{***} & 0.657\sig{***} & 0.704\sig{***} & 0.622\sig{***} \\
\end{longtable}
}
{\footnotesize
\setlength{\tabcolsep}{4pt}
\renewcommand{\arraystretch}{1.05}
\begin{longtable}{lcccccccc}
\caption{\textbf{Brier score per finding on MIMIC-CXR and CheXpert.} Brier score of the confidence score (CS) after temperature scaling (Temp.), Platt scaling (Platt) and isotonic regression (Iso.), and of the refined diagnostic probabilities of SGRE (ours) with different meta-models: a random forest (RF), gradient-boosted trees (XGB) and ridge-penalized logistic regression (Ridge). Lower values are better. $^{*}$, $^{**}$, $^{***}$ Brier score of the RF significantly lower than after the respective calibration at $P<0.05$, $P<0.01$ and $P<0.001$ (paired $t$-test on per-study squared errors with Holm correction across the 88 model--finding pairs of each dataset, separately for each calibration). --, not available: ridge regression could not be fitted because one predicted class contained too few correct or incorrect predictions.}\label{stab:brier}\\
\toprule
 & \multicolumn{3}{c}{Medical VLMs} & \multicolumn{5}{c}{General-purpose VLMs} \\
\cmidrule(lr){2-4}\cmidrule(l){5-9}
Method & MG-27B & MG-4B & MG-1.5 & G-27B & G-4B & Mistral & Qwen3 & LLaVA \\
\midrule
\endfirsthead
\multicolumn{9}{l}{\textit{Supplementary Table \thetable\ continued}}\\
\toprule
 & \multicolumn{3}{c}{Medical VLMs} & \multicolumn{5}{c}{General-purpose VLMs} \\
\cmidrule(lr){2-4}\cmidrule(l){5-9}
Method & MG-27B & MG-4B & MG-1.5 & G-27B & G-4B & Mistral & Qwen3 & LLaVA \\
\midrule
\endhead
\midrule
\multicolumn{9}{r@{}}{\textit{continued on next page}}\\
\endfoot
\bottomrule
\endlastfoot
\multicolumn{9}{c}{\textbf{MIMIC-CXR}} \\*
\addlinespace[2pt]
\multicolumn{9}{l}{\textit{Atelectasis}} \\* \addlinespace[2pt]
Temp. & 0.2562\sig{***} & 0.2362\sig{***} & 0.2521\sig{***} & 0.2953\sig{***} & 0.2409\sig{***} & 0.2638\sig{***} & 0.2100\sig{***} & 0.2450\sig{***} \\*
Platt & 0.1990\sig{***} & 0.1997\sig{***} & 0.2130\sig{***} & 0.2250\sig{***} & 0.2241\sig{***} & 0.2227\sig{***} & 0.2086\sig{***} & 0.2167\sig{***} \\*
Iso. & 0.1969\sig{***} & 0.1995\sig{***} & 0.2113\sig{***} & 0.2249\sig{***} & 0.2249\sig{***} & 0.2249\sig{***} & 0.2064\sig{***} & 0.2249\sig{***} \\*
\oursrule \ours \multicolumn{9}{l}{\textbf{SGRE (ours)}} \\* \ours RF & 0.1800\sig{} & 0.1771\sig{} & 0.1784\sig{} & 0.2104\sig{} & 0.2101\sig{} & 0.2082\sig{} & 0.1968\sig{} & 0.2148\sig{} \\*
\ours XGB & 0.1788\sig{} & 0.1765\sig{} & 0.1773\sig{} & 0.2099\sig{} & 0.2102\sig{} & 0.2072\sig{} & 0.1961\sig{} & 0.2140\sig{} \\
\end{longtable}
}
{\footnotesize
\setlength{\tabcolsep}{3pt}
\renewcommand{\arraystretch}{1.05}
\begin{longtable}{@{}l>{\raggedright\arraybackslash}p{0.38\textwidth}rrcc@{}}
\caption{\textbf{All failure modes of the confidence score.} For each finding and VLM, the feature values in whose studies the refined probability improved over Platt scaling more than in all other studies, with an effect size of at least 0.2 and significantly on both datasets (Section~\ref{sec:failure_method}), ordered by effect size. No failure modes were found for fracture. $n$, number of studies with the feature value on MIMIC-CXR/CheXpert, of 20,000 each. ES, effect size of the improvement in squared error relative to all other studies, averaged over the two datasets. $\Delta$BS, reduction in Brier score relative to Platt scaling in the studies with the feature value and in all other studies.}
\label{stab:failure_modes}\\
\toprule
 & & & & \multicolumn{2}{c}{$\Delta$BS, failure mode/other studies} \\
\cmidrule(l){5-6}
VLM & Feature value & $n$ & ES & MIMIC-CXR & CheXpert \\
\midrule
\endfirsthead
\multicolumn{6}{@{}l}{\textit{Supplementary Table \thetable\ continued}}\\
\toprule
 & & & & \multicolumn{2}{c}{$\Delta$BS, failure mode/other studies} \\
\cmidrule(l){5-6}
VLM & Feature value & $n$ & ES & MIMIC-CXR & CheXpert \\
\midrule
\endhead
\midrule
\multicolumn{6}{r@{}}{\textit{continued on next page}}\\
\endfoot
\bottomrule
\endlastfoot
\multicolumn{6}{@{}l}{\textit{Atelectasis (107)}} \\*
MG-27B & abnormally opaque structure morphologic abnormality: region = middle & 127/237 & 0.64 & 0.163/0.018 & 0.074/0.011 \\
 & abnormally opaque structure morphologic abnormality: location = mid lung region & 139/239 & 0.61 & 0.149/0.018 & 0.074/0.011 \\
 & consolidation: region = peripheral & 440/347 & 0.55 & 0.117/0.017 & 0.072/0.011 \\
 & abnormally opaque structure morphologic abnormality: location = mid and lobe & 141/259 & 0.53 & 0.139/0.018 & 0.052/0.011 \\
 & airspace opacity: region = peripheral & 375/249 & 0.51 & 0.114/0.017 & 0.063/0.011 \\
 & pulmonary edema: severity = severe & 315/455 & 0.49 & 0.128/0.017 & 0.066/0.011 \\
 & consolidation: location = lung & 526/444 & 0.48 & 0.109/0.017 & 0.059/0.011 \\
\end{longtable}
}

\section{Choice of meta-model and contribution of CS}\label{app:ablations}

To assess whether the results depend on the meta-model, two alternatives were fitted to the same inputs and folds as RF: ridge-penalized logistic regression with the penalty chosen by glmnet, and gradient-boosted trees (XGBoost) tuned with mlr3. To assess the contribution of CS, RF was also fitted without it (Table~\ref{stab:ablations}).

\begin{table}[pos=t]
\caption{\textbf{Ablations: choice of meta-model and contribution of CS.} Mean over 11 findings of the correctness AUC of the reliability estimate, and of the diagnostic AUC and Brier score of the refined diagnostic probability, for semantically grounded reliability estimation (SGRE) with different meta-models: random forest (RF, as in Table~\ref{tab:auc}), gradient-boosted trees (XGB) and ridge-penalized logistic regression (Ridge), and of the diagnostic AUC for RF without the confidence score (CS) as input (RF w/o CS). Arrows indicate whether higher ($\uparrow$) or lower ($\downarrow$) values are better, and XGB achieved the best value for every VLM, metric and dataset. VLM names are abbreviated as in Table~\ref{tab:models}.}
\label{stab:ablations}
\centering
\footnotesize
\setlength{\tabcolsep}{4pt}
\renewcommand{\arraystretch}{1.1}
\begin{tabular}{lcccccccc}
\toprule
 & \multicolumn{3}{c}{Medical VLMs} & \multicolumn{5}{c}{General-purpose VLMs} \\
\cmidrule(lr){2-4}\cmidrule(l){5-9}
Meta-model & MG-27B & MG-4B & MG-1.5 & G-27B & G-4B & Mistral & Qwen3 & LLaVA \\
\midrule
\multicolumn{9}{c}{\textbf{MIMIC-CXR}} \\
\addlinespace[2pt]
\multicolumn{9}{l}{\textit{Correctness AUC $\uparrow$}} \\
\addlinespace[2pt]
RF & 0.879 & 0.881 & 0.897 & 0.817 & 0.833 & 0.780 & 0.835 & 0.710 \\
XGB & 0.881 & 0.883 & 0.899 & 0.818 & 0.834 & 0.784 & 0.837 & 0.715 \\
Ridge & 0.870 & 0.873 & 0.894 & 0.809 & 0.828 & 0.768 & 0.820 & 0.692 \\
\addlinespace[6pt]
\multicolumn{9}{l}{\textit{Diagnostic AUC $\uparrow$}} \\
\addlinespace[2pt]
RF & 0.777 & 0.784 & 0.779 & 0.629 & 0.633 & 0.640 & 0.706 & 0.604 \\
RF w/o CS & 0.775 & 0.782 & 0.778 & 0.629 & 0.634 & 0.640 & 0.702 & 0.596 \\
XGB & 0.780 & 0.785 & 0.782 & 0.633 & 0.635 & 0.647 & 0.709 & 0.609 \\
Ridge & 0.757 & 0.766 & 0.761 & 0.604 & 0.607 & 0.615 & 0.677 & 0.572 \\
\addlinespace[6pt]
\multicolumn{9}{l}{\textit{Brier score $\downarrow$}} \\
\addlinespace[2pt]
RF & 0.1066 & 0.1052 & 0.1065 & 0.1294 & 0.1294 & 0.1284 & 0.1192 & 0.1322 \\
XGB & 0.1059 & 0.1046 & 0.1056 & 0.1293 & 0.1292 & 0.1279 & 0.1187 & 0.1318 \\
Ridge & 0.1083 & 0.1069 & 0.1078 & 0.1313 & 0.1305 & 0.1296 & 0.1211 & 0.1335 \\
\midrule
\multicolumn{9}{c}{\textbf{CheXpert}} \\
\addlinespace[2pt]
\multicolumn{9}{l}{\textit{Correctness AUC $\uparrow$}} \\
\addlinespace[2pt]
RF & 0.854 & 0.865 & 0.845 & 0.808 & 0.793 & 0.800 & 0.809 & 0.634 \\
XGB & 0.857 & 0.867 & 0.848 & 0.810 & 0.794 & 0.803 & 0.813 & 0.639 \\
Ridge & 0.848 & 0.859 & 0.841 & 0.797 & 0.781 & 0.790 & 0.794 & 0.599 \\
\addlinespace[6pt]
\multicolumn{9}{l}{\textit{Diagnostic AUC $\uparrow$}} \\
\addlinespace[2pt]
RF & 0.763 & 0.766 & 0.763 & 0.601 & 0.600 & 0.618 & 0.683 & 0.586 \\
RF w/o CS & 0.760 & 0.764 & 0.759 & 0.600 & 0.600 & 0.617 & 0.680 & 0.576 \\
XGB & 0.765 & 0.770 & 0.766 & 0.607 & 0.602 & 0.625 & 0.688 & 0.591 \\
Ridge & 0.744 & 0.750 & 0.752 & 0.568 & 0.563 & 0.586 & 0.653 & 0.546 \\
\addlinespace[6pt]
\multicolumn{9}{l}{\textit{Brier score $\downarrow$}} \\
\addlinespace[2pt]
RF & 0.1144 & 0.1138 & 0.1149 & 0.1381 & 0.1380 & 0.1366 & 0.1280 & 0.1393 \\
XGB & 0.1136 & 0.1130 & 0.1140 & 0.1379 & 0.1378 & 0.1360 & 0.1274 & 0.1389 \\
Ridge & 0.1162 & 0.1156 & 0.1168 & 0.1396 & 0.1391 & 0.1378 & 0.1297 & 0.1396 \\
\botrule
\end{tabular}
\end{table}

\printcredits

\section*{Ethics statement}
This study used only publicly available, de-identified data. Additional ethical approval was therefore not required.

\section*{Data availability}
MIMIC-CXR and MIMIC-CXR-JPG are available to credentialed users through PhysioNet (\url{https://physionet.org/content/mimic-cxr-jpg/}). CheXpert and CheXpert Plus are available from the Stanford Center for Artificial Intelligence in Medicine and Imaging (\url{https://aimi.stanford.edu/}). 

The code, study identifiers of all samples used for feature space construction and evaluation, the annotation schema and the complete feature space with its allowed values are available at \url{https://github.com/ulyavedenina/sgre}. Report-derived annotations, reference labels and VLM outputs cannot be redistributed but are available from the corresponding author to researchers with approved access to the source datasets.

\section*{Declaration of competing interest}
The authors declare no competing interests.

\section*{Declaration of generative AI and AI-assisted technologies in the manuscript preparation process}
Apart from the language models that are part of the method, described above, we used ChatGPT (OpenAI, GPT-5 series models) and Claude Opus 5.5 (Anthropic) for targeted coding assistance, debugging, and feedback on experimental design and implementation details. Neither was used to develop core research ideas, formulate hypotheses, or create data. Additionally, Claude Opus 5.5 assisted with refining parts of the manuscript, improving clarity and readability, checking and formatting tables, developing plotting utilities, and debugging LaTeX compilation. All AI-assisted work was reviewed by the authors: code suggestions were manually inspected and tested, and AI-suggested interpretations were checked against the results. The authors take full responsibility for the final content of this work, including text, code, and artifacts developed with AI assistance.

\section*{Acknowledgements}
This work was funded by the Deutsche Forschungsgemeinschaft (DFG, German Research Foundation) – GRK 3012 – 520750254 (kemai.uni-ulm.de). The funder had no role in study design, data collection, analysis and interpretation, writing of the report, or the decision to submit the article for publication.

\bibliographystyle{unsrtnat}

\bibliography{cas-refs}

\end{document}